\PassOptionsToPackage{table}{xcolor}
\documentclass{gammarobot}
\usepackage[utf8]{inputenc}
\usepackage[normalem]{ulem}
\usepackage{pdfrender}
\usepackage{amsmath,amssymb,amsfonts,amsthm,mathtools}
\usepackage{tabularx,makecell,adjustbox}
\usepackage[ruled,vlined]{algorithm2e}
\usepackage{fancyhdr}
\fancypagestyle{gammaTeleAI}{%
  \fancyhf{}
  \fancyhead[C]{\small\sffamily Gamma Robotics / TeleAI}
  \fancyfoot[C]{\thepage}
  \renewcommand{\headrulewidth}{\ifnum\value{page}>1 0.3pt\else 0pt\fi}
  
}
\makeatletter
\let\ps@plain\ps@gammaTeleAI
\makeatother
\DeclareRobustCommand{\metaicon}[2]{%
  \makebox[1.35em][c]{\raisebox{-0.18em}{\includegraphics[height=#1]{#2}}}\hspace{0.35em}%
}
\renewcommand\project[1]{\metadata[\metaicon{1.05em}{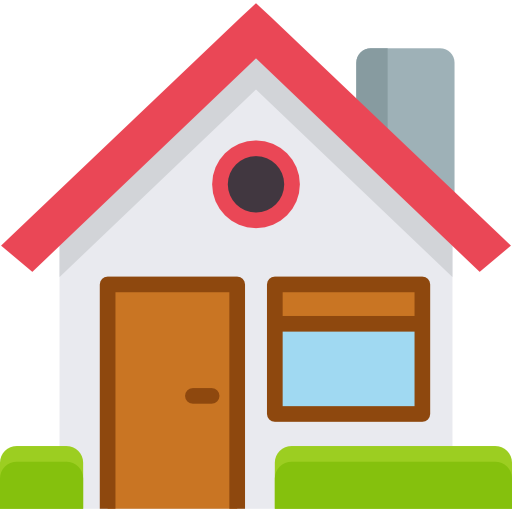}Project]{#1}}
\renewcommand\code[1]{\metadata[\metaicon{1.25em}{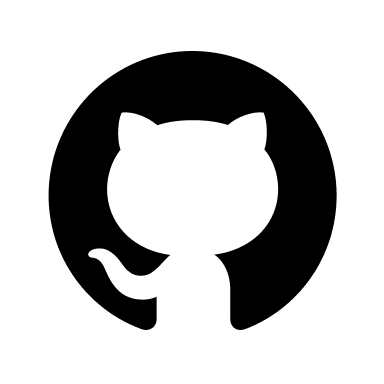}Code]{#1}}
\renewcommand\model[1]{\metadata[\metaicon{1.25em}{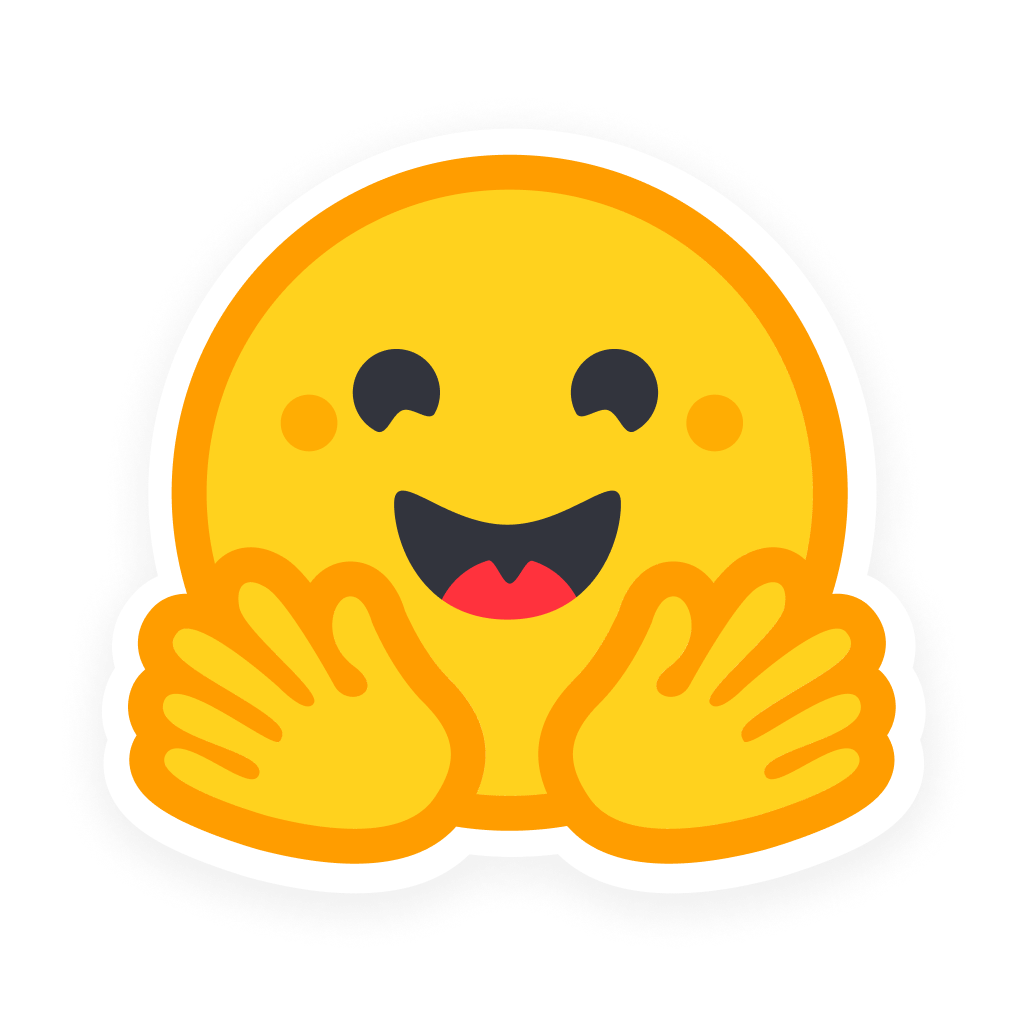}Model]{#1}}

\newcommand{\authnote}[2][]{%
  \ifx&#1&%
    $\ll$\textsf{\footnotesize #2}$\gg$
  \else
    $\ll$\textsf{\footnotesize #1$\Vert$#2}$\gg$
  \fi
}

\newcommand{\ours}{$\gamma_0$}
\newcommand{\locoBest}[1]{\textpdfrender{TextRenderingMode=FillStroke,LineWidth=0.28pt}{\textbf{#1}}}

\title{Gamma-Zero (\ours{}): A Coarse-to-Fine World-Action Model for Humanoid Loco-Manipulation}
\author[1,2\dagger\ddagger]{\text{Jiakun Zheng}}
\author[1,3\ddagger]{\text{Zehao Yu}}
\author[1,4\ddagger]{\text{Feng Jian}}
\author[1]{\text{Jiyuan Shi}}
\author[1,5*]{\text{Chenjia Bai}}
\author[1*]{\text{Xuelong Li}}
\affiliation[1]{Institute of Artificial Intelligence (TeleAI), China Telecom}
\affiliation[2]{Northwestern Polytechnical University}
\affiliation[3]{Fudan University}
\affiliation[4]{Shanghai Jiao Tong University}
\affiliation[5]{Gamma Robotics}
\contribution{\textsuperscript{$\dagger$}Project Lead\quad\textsuperscript{$\ddagger$}Equal contribution\quad\textsuperscript{*}Corresponding authors}
\hypersetup{pdfauthor={Jiakun Zheng, Zehao Yu, Feng Jian, Jiyuan Shi, Junyu Gao, Chenjia Bai, Xuelong Li}}
\date{\today}
\project{\url{https://gamma0-robotics.github.io}}
\code{\url{https://github.com/Gamma-Robot/Gamma-Zero}}
\model{\url{https://huggingface.co/GammaRobotics/Gamma-Zero}}
\metadata[Correspondence to]{Xuelong Li (\email{xuelong\_li@ieee.org}), Chenjia Bai (\email{baichenjia@gammarobotics.com.cn})\\ \\ }

\abstract{Humanoid whole-body loco-manipulation requires continuous coordination between how a robot moves through its environment and how it interacts with objects. Learning such coordination across diverse tasks and environments remains challenging, particularly given the cost of collecting large-scale whole-body demonstrations. In this report, we present Gamma-Zero (\ours{}), a coarse-to-fine world-action model for humanoid whole-body loco-manipulation. Our approach builds on the observation that the same hand--object interaction can be realized through different whole-body motions. This flexibility allows us to learn interaction priors from large-scale egocentric human demonstrations and use them to guide whole-body motion generation. \ours{} operates at three levels of abstraction. System~2 jointly predicts future egocentric video and interaction trajectories to indicate the high-level intent. Then System~1 generates the coordinated whole-body motion for humanoid robots that realize the anticipated interactions. The resulting motions are translated to low-level motor commands by System 0 via a high-frequency whole-body humanoid controller. Within a single denoising process, interaction-mediated asymmetric attention gives System~1 access to visual context only through the evolving interaction states of System~2. We train \ours{} on over 11{,}000 hours of egocentric manipulation demonstrations with varying levels of motion annotation. Extensive evaluations on LocoManiLab and HumanoidArena demonstrate the competitive performance of \ours{} across diverse humanoid loco-manipulation tasks, particularly those requiring sustained coordination between locomotion and object manipulation. In real-world experiments on the physical robot, \ours{} outperforms all evaluated baselines, demonstrating its ability to coordinate whole-body movements across successive interactions in everyday environments.}

\begin{document}
\maketitle

\section{Introduction}
\label{sec:introduction}

\begin{flushright}
\emph{``Consciousness is in the first place not a matter of `I think that' but of `I can'.''}\\
Maurice Merleau-Ponty, \emph{Phenomenology of Perception}
\end{flushright}

\begin{figure}[!ht]
    \centering
    \includegraphics[width=\linewidth]{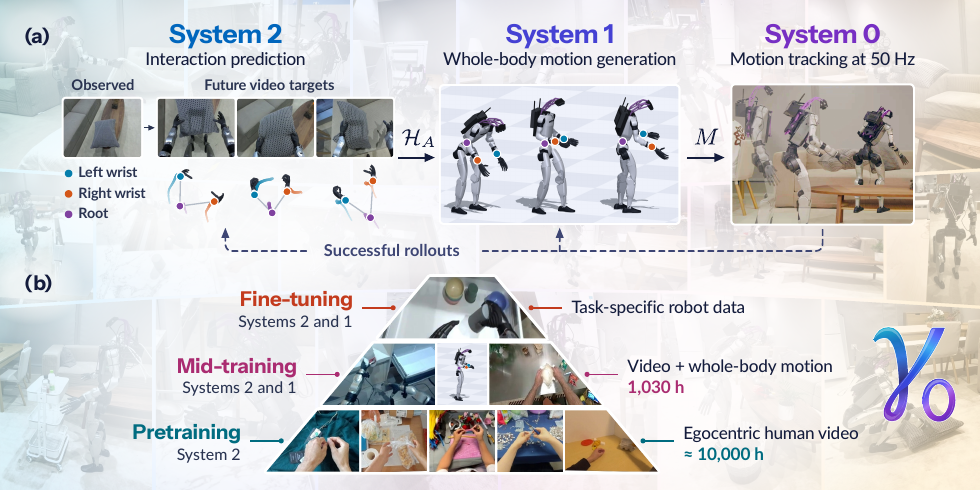}
    \caption{\textbf{Whole-body loco-manipulation with \ours{}.} \textbf{(a)} System~2 jointly predicts future video and interaction trajectories. System~1 maps interaction to the motion reference tracked by System~0. \textbf{(b)} The pyramid shows data for pretraining, mid-training, and fine-tuning from bottom to top.}
    \label{fig:gamma0_intro}
\end{figure}

\looseness=-1
Recent advances in artificial intelligence have greatly expanded what multimodal models can perceive, understand, and reason about. A fundamental ambition of embodied intelligence is to extend these capabilities into the physical world, where intelligence finds expression through action. For a humanoid robot, \emph{``I can''} means translating a task goal into coordinated whole-body action. The dexterity with which it manipulates objects is inseparable from the mobility of its entire body. Where the robot steps and how it coordinates arm extension with torso motion determine which objects it can reach and how it can manipulate them. In turn, physical interactions with the environment continuously constrain how the body can move. Achieving such coordination across diverse tasks and environments makes whole-body loco-manipulation one of the most challenging pursuits in humanoid robotics~\citep{hu2026openhlm,wang2026humanoidarena}. Recent efforts toward this goal have followed two directions. One line of research leverages the spatial reasoning and task planning capabilities of large multimodal models to guide robots through complex physical tasks. Given task instructions and information about the surrounding scene, multimodal agents can directly plan robot actions and generate motion commands or executable programs for task execution~\citep{jedlicki2026frontier,huang2026rax,lu2026hitch,xu2026sparsetobody}. However, online decision-making with large multimodal models can incur substantial inference latency~\citep{jedlicki2026frontier,lu2026hitch}. For robots with limited onboard computing resources, offloading inference to edge servers introduces a trade-off between computational efficiency and communication latency~\citep{an2026aiflow,shao2026aiflow}. These latency constraints make it challenging to continuously adapt whole-body motion to changes in the environment. Meanwhile, vision--language--action models (VLAs) and world-action models (WAMs) have demonstrated promising capabilities in learning robot manipulation directly from multimodal observations and instructions~\citep{intelligence2025pi05,zheng2025xvla,li2025uva,ye2026world}. Extending these models to general-purpose humanoid loco-manipulation~\citep{jiang2026wholebodyvla,wei2026psi0,engineai2026awakenhi,zheng2026motionwam,qin2026wbwam,heng2026wedream}, however, requires learning the intricate coordination of the entire body from experience, while collecting large-scale demonstrations that capture both object interaction and synchronized whole-body motion remains costly. In this context, large-scale egocentric human manipulation data offer a promising opportunity to learn interaction priors without requiring full-body annotations. These priors can subsequently guide whole-body motion generation.

\enlargethispage{5pt}
In this report, we present Gamma-Zero (\ours{}), a world-action model for humanoid whole-body loco-manipulation. Our approach is guided by the view that humanoid intelligence operates at multiple levels of abstraction, each addressing a distinct aspect of physical interaction and drawing on different forms of experience. In particular, \emph{the same hand--object interaction can be realized with different postures and body placements}. This flexibility allows us to learn interaction priors from egocentric human hand motion and use them to guide the movements of a robot with a different body. As shown in Fig.~\ref{fig:gamma0_intro}, our system operates at three levels. \textbf{System~2} anticipates the interaction by jointly predicting future egocentric video, root motion, root-relative wrist trajectories, and hand configurations. \textbf{System~1} completes this coarse description with root and joint trajectories that coordinate the legs, torso, and arms to realize the interaction. \textbf{System~0} translates the generated whole-body motion into low-level motor commands, using high-frequency proprioceptive feedback to track the reference trajectory and maintain balance.

The hierarchical design of \ours{} allows us to leverage egocentric human demonstrations with different levels of motion annotation. We organize these data into a pyramid that mirrors the coarse-to-fine progression from interaction prediction to whole-body motion generation. At its base, we pretrain System~2 on approximately 10{,}000 hours of egocentric human manipulation video, combining in-house recordings with two public datasets, EgoDex~\citep{hoque2025egodex} and EgoVerse~\citep{punamiya2026egoverse}. During pretraining, System~2 jointly predicts future video, root motion, root-relative wrist trajectories, and hand configurations, learning how humans move and interact with their surroundings without requiring full-body joint annotations. During mid-training, we jointly train Systems~2 and~1 on 1{,}030 hours of egocentric video synchronized with robot whole-body motion. While System~2 continues to refine its interaction predictions, System~1 learns to realize these interactions through coordinated movements of the legs, torso, and arms. Finally, we fine-tune both systems on task-specific robot demonstrations for physical deployment. System~0 is trained separately for whole-body motion tracking in physics simulation~\citep{wang2026echo}.

Systems~2 and~1 implement this coarse-to-fine organization within a single denoising process. We introduce \emph{interaction-mediated asymmetric attention} to regulate the flow of information between the two systems. Within System~2, mutual attention between future video and interaction tokens allows the model to jointly refine the anticipated interaction and its visual consequences. As System~1 generates whole-body motion, it draws visual context exclusively from the evolving hidden states of the interaction tokens. This connection is unidirectional, preventing whole-body motion tokens from influencing either prediction in System~2. Geometric consistency losses further encourage the two systems to agree on root and wrist motion. At deployment, we record the robot's egocentric observations, proprioceptive states, and motion commands. Each successful rollout captures both how the robot interacts with its surroundings and how it coordinates its entire body to realize these interactions. As successful trajectories accumulate, they can be incorporated into the joint training of Systems~2 and~1, establishing a feedback loop between real-world deployment and policy learning.

We evaluate \ours{} on two complementary benchmarks for humanoid loco-manipulation. LocoManiLab~\citep{wang2026locomanilab} tests performance across household tasks and scene layouts, while HumanoidArena~\citep{wang2026humanoidarena} emphasizes interactions that require precise body placement and postural adjustments. \ours{} achieves strong results on both benchmarks. Real-world trials on the Unitree G1 further demonstrate reliable coordination of stepping, reaching, and object manipulation. We examine the contributions of egocentric pretraining and whole-body mid-training by omitting each stage in turn. A separate ablation compares our asymmetric attention mask with a variant that allows System~1 to attend directly to current image tokens. These ablations support our progressive training recipe and the use of asymmetric attention to guide whole-body motion generation through evolving interaction predictions.

\section{Related Work}
\label{sec:relate}

\subsection{Humanoid Loco-manipulation}

A common strategy for humanoid loco-manipulation is to learn priors from heterogeneous data, such as vision--language data, human motion, and egocentric video, and transfer them to whole-body control. How well these priors transfer depends on how fine-grained their supervision is and on whether the interaction representation stays consistent across training stages.
Humanoid-VLA~\citep{ding2025humanoid}, the GR00T N1 series~\citep{bjorck2025gr00t,gear2025gr00tn16,nvidia2026grootn17}, $\Psi_0$~\citep{wei2026psi0}, WholeBodyVLA~\citep{jiang2026wholebodyvla}, HEX~\citep{bai2026hex}, OpenHLM~\citep{hu2026openhlm}, HAF~\citep{gu2026haf}, and HumanPlus~\citep{fu2024humanplus} connect vision--language or human-motion priors to whole-body control through interface switching or a unified control space.
At the control level, recent advances improve whole-body motion tracking through test-time command optimization~\citep{xie2026ttco} and enable terrain-adaptive teleoperation through onboard perception~\citep{miao2026nexus}.
HOMIE~\citep{ben2025homie}, HuMI~\citep{nai2026humi}, $\lambda_0$~\citep{lambda2026}, EgoHumanoid~\citep{shi2026egohumanoid}, and Being-H0.5~\citep{luo2026beingh05} expand hand and whole-body interaction experience through teleoperation collection or egocentric human data, and whole-body routes generally require retargeting into the target embodiment.
OASIS~\citep{yu2026oasis} uses teleoperation in simulation to collect demonstrations for real-world humanoid loco-manipulation.
These approaches can draw on heterogeneous data, but their interaction representation often changes between training stages or is merged early into a single whole-body representation. Few keep an interaction representation that can still be trained on data without whole-body joint labels.
Closest to our approach, $\lambda_0$~\citep{lambda2026} pretrains a vision--language backbone to predict hand motion and conditions a whole-body action expert on its features, WB-WAM~\citep{qin2026wbwam} incorporates heterogeneous body and hand supervision into joint video and action modeling, and Kimodo-Policy~\citep{wang2026kimodopolicy} draws on a pretrained motion model to generate whole-body actions.
In contrast, \ours{} keeps a dedicated Interaction Expert across all training stages. Egocentric data without whole-body joint labels therefore continue to supervise the interaction representation from which whole-body motion is generated, even when paired whole-body data are limited.

\subsection{World-Action Model}

World-action models couple action generation with prediction of future dynamics, and most build on large video models such as Cosmos~\citep{agarwal2025cosmos} and Wan~\citep{wan2025wan22}.
Video Prediction Policy~\citep{hu2024video}, mimic-video~\citep{pai2025mimic}, and Vidar~\citep{feng2025vidar} decode actions from predicted visual transitions; WorldVLA~\citep{cen2025worldvla}, UWM~\citep{zhu2025unified}, Motus~\citep{bi2026motus}, and Causal World Modeling~\citep{li2026causal} connect video and action through shared or autoregressive representations; DreamZero~\citep{ye2026world}, DiT4DiT~\citep{ma2026dit4dit}, $\tau_0$-WM~\citep{zhou2026tau_0}, the modular OpenWAM~\citep{wang2026openwam}, the composable OpenWAM~\citep{yu2026openwam}, VideoVLA~\citep{shen2026videovla}, the Unified Video Action Model~\citep{li2025uva}, and GR-2~\citep{cheang2024gr} instead generate video and actions jointly.
Cosmos Policy~\citep{kim2026cosmos} and Video Generators Are Robot Policies~\citep{liang2025video} turn pretrained video models into policies, whereas Fast-WAM~\citep{yuan2026fast}, ImageWAM~\citep{zhang2026imagewam}, and Being-H0.7~\citep{luo2026beingh07} avoid dense video generation through inference-time omission, image-editing caches, and latent-query alignment, respectively.
DreamGen~\citep{jang2025dreamgen} and Genie Envisioner~\citep{liao2026genie} use video world models to synthesize robot trajectories and to build policy-evaluation platforms, respectively, while DINO-WM~\citep{zhou2024dino}, EgoWAM~\citep{li2026egowam}, and DreamDojo~\citep{gao2026dreamdojo} build transferable priors from non-pixel representations or human video.

When the paradigm extends to humanoids, the focus shifts to whole-body representations and expert information flow.
MotionWAM~\citep{zheng2026motionwam} and $\omega$-0~\citep{li2026omega} condition whole-body actions on video dynamics; Being-M0.7~\citep{yue2026being} freezes a vision--motion prior and injects it into an action expert.
WB-WAM~\citep{qin2026wbwam} and the motion-prior WholeBodyWAM~\citep{zhang2026wholebodywam} introduce explicit whole-body actions or scalable motion priors into joint modeling; the WBC-grounded WholeBodyWAM~\citep{li2026wholebodywam} connects manipulation and the body through a whole-body action interface, and HWAM~\citep{yang2026humanoid} jointly generates actions and post-execution proprioception.
Most of these designs either predict whole-body actions in a single unified action space or couple visual, motion, and action branches through bidirectional interactions. Few keep a dedicated interaction representation that the body branch can read from but not modify.
Building on joint video--interaction modeling, \ours{} adds a Whole-Body Motion Expert that receives visual context only through the Interaction Expert's hidden states. An asymmetric attention mask prevents video and interaction tokens from attending to whole-body motion tokens.

\section{Method}
\label{sec:method}

\begin{figure*}[!ht]
    \centering
    \includegraphics[width=\linewidth]{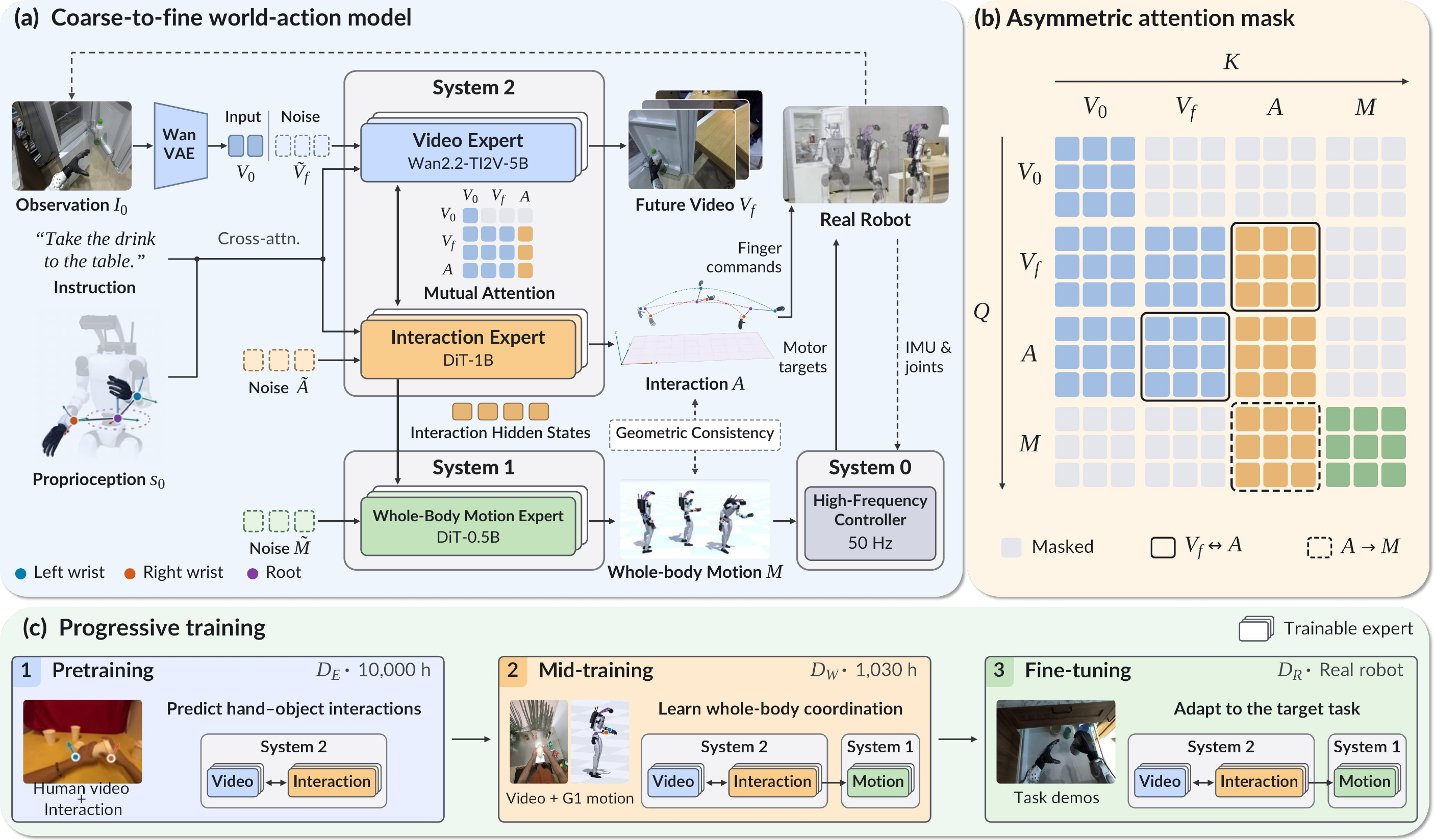}
    \caption{\textbf{Overview of \ours{}.} \textbf{(a)} System~2 jointly predicts future video latents $V_f$ and interaction trajectories $A$, guiding System~1 to generate whole-body motion $M$ for System~0 to track. \textbf{(b)} Mutual attention couples $V_f$ and $A$, while visual information reaches System~1 exclusively through the interaction states $\mathcal{H}_A$. Colors indicate the modality of the key and value tokens, with gray denoting masked entries. \textbf{(c)} Training progresses from egocentric manipulation pretraining to joint mid-training on whole-body demonstrations and task-specific fine-tuning.}
    \label{fig:gamma0_method}
\end{figure*}

We formulate humanoid whole-body loco-manipulation as the joint generation of hand--object interactions and the whole-body motions that realize them. In \ours{}, both predictions evolve within a single denoising process, with the anticipated interaction guiding the refinement of whole-body motion. This coarse-to-fine principle underlies the three design choices illustrated in Fig.~\ref{fig:gamma0_method}: 
\begin{itemize}
    \item \textbf{Coarse-to-fine world-action model.} System~2 jointly anticipates the interaction and its visual consequences, while System~1 generates the coordinated whole-body motion required to realize the anticipated interaction. System~0 tracks the resulting motion reference through high-frequency feedback.
    \item \textbf{Interaction-mediated asymmetric attention.} Within System~2, mutual attention couples future video and interaction prediction. To encourage whole-body motion generation to follow the anticipated interaction and reduce reliance on task-irrelevant visual cues, we prevent System~1 from directly attending to current or future video tokens. Visual context reaches System~1 exclusively through the evolving interaction states of System~2.
    \item \textbf{Progressive training recipe.} We pretrain System~2 on large-scale egocentric human manipulation videos paired with end-effector trajectories but without whole-body annotations. During mid-training, Systems~2 and~1 learn jointly from egocentric videos synchronized with the robot's whole-body motion. Finally, we fine-tune both systems on task-specific robot demonstrations.
\end{itemize}

\subsection{Coarse-to-Fine World-Action Model}
\label{sec:problem_formulation}

Given an egocentric image $I_0$, a language instruction $\ell$, and proprioception $s_0$, \ours{} jointly predicts future video and two representations of the robot's action over $H$ steps. In Fig.~\ref{fig:gamma0_method}(a), System~2 specifies how the pelvis and hands move through the scene, while System~1 determines how the whole body can realize these trajectories.

\paragraph{System~2 anticipates the interaction.}
During whole-body loco-manipulation, the robot's egocentric view evolves with both its own movement and the response of objects to its actions. System~2 captures this relationship through two coupled diffusion transformers (DiTs) that jointly predict the interaction trajectory and its visual consequences. The \textbf{Video Expert}, initialized from Wan2.2-TI2V-5B~\citep{wan2025wan22}, predicts future egocentric video latents $V_f$ on a spatiotemporal grid. The \textbf{Interaction Expert} predicts the interaction trajectory $A=(a_k)_{k=1}^{H}$ using one token per action step.

The Wan video VAE encodes the current image $I_0$ into a visual latent $V_0$. Both experts access $V_0$ through joint attention while incorporating the language instruction $\ell$ and proprioceptive state $s_0$ through cross-attention. The state $s_0$ comprises the current root-relative wrist poses, root tilt, and hand configurations.

To capture the coordination between locomotion and manipulation, we represent each interaction step by the root motion, root-relative wrist poses, and hand configurations. The root motion $r_k^A\in\mathbb{R}^9$ encodes the local displacement, yaw increment, root height, roll, and pitch at time step $k$.

For each hand $j\in\{L,R\}$, we represent its wrist pose in the root frame by a 3D position $p_k^j\in\mathbb{R}^3$ and a continuous 6D rotation representation $\rho_k^j\in\mathbb{R}^6$~\citep{zhou2019rotation}. The resulting wrist pose is given by
\begin{equation}
    e_k^j=[p_k^j,\rho_k^j]\in\mathbb{R}^9.
    \label{eq:relative_wrist}
\end{equation}
Together with the hand configurations $h_k^j\in\mathbb{R}^6$, the complete interaction representation at each time step is given by
\begin{equation}
    a_k=[e_k^L,e_k^R,r_k^A,h_k^L,h_k^R]\in\mathbb{R}^{39}.
    \label{eq:interaction_representation}
\end{equation}

\begin{samepage}
Conditioned on $c=(V_0,\ell,s_0)$, System~2 models the joint distribution of future egocentric video latents $V_f$ and the interaction trajectory $A$ over a prediction horizon of $H$ steps,
\begin{equation}
    (V_f,A)\sim p_\theta(\cdot\mid c),
    \qquad A=(a_k)_{k=1}^{H}.
    \label{eq:system2_output}
\end{equation}
\end{samepage}

\paragraph{System~1 completes the whole-body motion.}
A humanoid can follow the same root and wrist paths with different postures and body placements. System~1 consists of a \textbf{Whole-Body Motion Expert}, a DiT that predicts a whole-body reference $M=(m_k)_{k=1}^{H}$. For the Unitree G1, each motion step consists of the root motion $r_k^M\in\mathbb{R}^9$ and the body joint positions $q_k\in\mathbb{R}^{29}$,
\begin{equation}
    m_k=[r_k^M,q_k]\in\mathbb{R}^{38}.
    \label{eq:action_representation}
\end{equation}
Following TextOp~\citep{xie2026textop}, we encode the transition from step $k$ to $k+1$ using the 3D displacement of the root and the change in yaw. We express the displacement in a local frame aligned with the robot's heading at step $k$. The remaining five dimensions capture the root height, roll, and pitch at step $k$. We retain the height as a scalar and encode each tilt angle $\alpha$ as $(\sin\alpha,\cos\alpha-1)$. Predicting the root motion in both systems allows us to compare their wrist trajectories in a common scene frame.

\paragraph{System~0 tracks the reference.}
System~0 uses proprioceptive feedback to track $M$ while the hands execute the synchronized finger commands from $A$. On the physical robot, we use the ECHO tracker~\citep{wang2026echo} at 50\,Hz.

\subsection{Interaction-Mediated Asymmetric Attention}
\label{sec:model_architecture}

As illustrated in Fig.~\ref{fig:gamma0_method}(b), we use an asymmetric attention mask to route visual information from the Video Expert to the Whole-Body Motion Expert through the Interaction Expert's hidden states.
Predicting future video allows the model to anticipate the visual consequences of an interaction. OpenWAM~\citep{wang2026openwam} demonstrates that action generation benefits from explicit access to future video tokens, with mutual attention providing further gains after embodied pretraining. Following this observation, we enable mutual attention between future video and interaction tokens in System~2, allowing the two experts to jointly refine the anticipated interaction and its visual consequences. The current observation tokens $V_0$ attend only to themselves, preserving a visual context independent of the evolving predictions.

For whole-body motion generation, we aim to learn coordination patterns that generalize across environments with different visual appearances. We therefore prevent the Whole-Body Motion Expert from directly attending to either current or future video tokens. Instead, motion tokens attend to the evolving hidden states of the Interaction Expert, which is explicitly trained to predict root motion, wrist poses, and hand configurations. This design encourages System~1 to coordinate whole-body motion around the anticipated interaction while limiting its reliance on task-irrelevant visual cues. Since interaction tokens attend to both current and future video tokens, System~1 retains indirect access to visual context through their hidden states. When environmental factors such as obstacles or uneven terrain constrain how an interaction can be realized, these interaction-relevant visual cues may inform the robot's postural adjustments. At each denoising step, System~1 conditions its motion prediction on the evolving interaction states of System~2, while System~2 predicts future video and interactions without access to whole-body motion tokens.

Formally, let $F_\theta$ and $G_\phi$ denote the denoising functions of Systems~2 and~1, parameterized by $\theta$ and $\phi$, respectively. At each denoising step, $\widetilde V_f$, $\widetilde A$, and $\widetilde M$ denote the noisy future video latents, interaction trajectory, and whole-body motion trajectory, respectively. The video stream uses a noise level $\sigma_V$, while the two action streams share a noise level $\sigma_A$. Given the conditioning inputs $c=(V_0,\ell,s_0)$, the two systems jointly predict the flow velocities as follows
\begin{equation}
    \begin{aligned}
        (\widehat v_{V_f},\widehat v_A,\mathcal H_A)
            &=F_\theta(\widetilde V_f,\widetilde A,c,\sigma_V,\sigma_A),\\
        \widehat v_M&=G_\phi(\widetilde M,\mathcal H_A,\sigma_A).
    \end{aligned}
    \label{eq:joint_velocity}
\end{equation}
Here, $\widehat v_{V_f}$, $\widehat v_A$, and $\widehat v_M$ denote the predicted flow velocities for future video, interaction, and whole-body motion, respectively. $\mathcal H_A$ denotes the collection of interaction token hidden states, through which System~2 guides whole-body motion generation in System~1.
Since $F_\theta$ does not depend on $\widetilde M$, System~2 can be pretrained without whole-body joint annotations. 

\begin{figure*}[!t]
    \centering
    \includegraphics[width=0.99\linewidth]{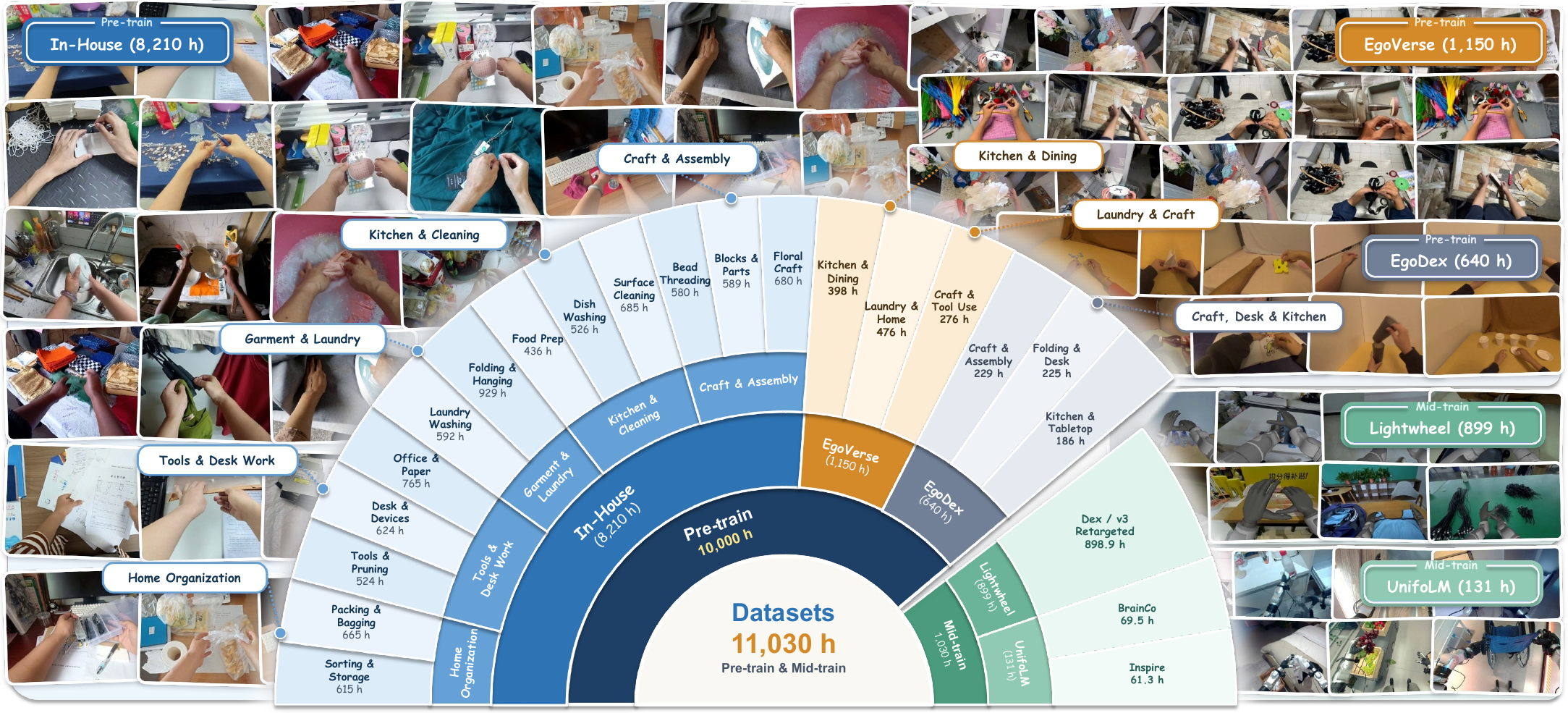}
    \caption{\textbf{Training datasets for \ours{}.} Pretraining uses egocentric manipulation data. Mid-training adds synchronized whole-body robot motion.}
    \label{fig:dataset}
\end{figure*}

\subsection{Progressive Training Recipe}
\label{sec:training_recipe}

As illustrated in Fig.~\ref{fig:gamma0_method}(c), we progressively extend supervision from egocentric interaction prediction to whole-body motion generation, followed by task-specific adaptation. Across all three stages, we adopt flow matching~\citep{lipman2023flow} as a unified training objective.

For each supervised stream $X\in\{V_f,A,M\}$, let $\bar X$ denote the clean target and $\epsilon_X\sim\mathcal N(0,I)$ denote Gaussian noise. At noise level $\sigma_X\in[0,1]$, we construct the noisy input and its corresponding target velocity as
\begin{equation}
    \widetilde X=(1-\sigma_X)\bar X+\sigma_X\epsilon_X,
    \qquad v_X^\star=\epsilon_X-\bar X.
    \label{eq:flow_interpolation}
\end{equation}
We train each expert to predict the target velocity through the flow-matching objective
\begin{equation}
    \mathcal F_X=
    \mathbb E\!\left[
        w_X(\sigma_X)
        \left\|\widehat v_X-v_X^\star\right\|_2^2
    \right],
    \label{eq:flow_matching}
\end{equation}
where $\widehat v_X$ is the predicted velocity in Eq.~\eqref{eq:joint_velocity} and $w_X$ is a noise-dependent weighting function. In practice, we average the squared errors over the supervised entries of each stream independently.

\paragraph{Pretraining.}
We pretrain the Video and Interaction Experts in System~2 on large-scale egocentric human manipulation demonstrations $\mathcal D_E$ to acquire visually grounded interaction priors without whole-body joint annotations. The pretraining objective is
\begin{equation}
    \mathcal L_{\mathrm{pre}}=\mathcal F_{V_f}+\mathcal F_A+\mathcal R_A,
    \label{eq:pretraining_objective}
\end{equation}
where $\mathcal F_{V_f}$ and $\mathcal F_A$ denote the flow-matching losses defined in Eq.~\eqref{eq:flow_matching} for future video latents and interaction trajectories, respectively. The root motion regularizer $\mathcal R_A$ penalizes deviations from the reference root trajectory and inconsistencies in the predicted height and tilt representations.

\paragraph{Mid-training.}
We introduce the Whole-Body Motion Expert in System~1 and jointly train all three experts on $\mathcal D_W$, which pairs egocentric video with whole-body robot motion. While System~2 continues to refine its interaction predictions, System~1 learns to realize the anticipated interactions through coordinated whole-body motion. To encourage geometric consistency between the two action representations, we introduce additional constraints on root and wrist motion. The joint training objective is
\begin{equation}
    \mathcal L_{\mathrm{mid}}=
    \mathcal F_{V_f}+\mathcal F_A+\mathcal F_M+\mathcal R_A+\mathcal R_M
    +\lambda_r\mathcal L_{\mathrm{root}}+\lambda_w\mathcal L_{\mathrm{wrist}},
    \label{eq:whole_body_objective}
\end{equation}
where $\mathcal F_M$ denotes the flow-matching loss for whole-body motion and $\mathcal R_M$ applies the same root motion regularization as $\mathcal R_A$ to System~1. The root consistency loss $\mathcal L_{\mathrm{root}}$ aligns the root trajectories predicted by both systems. The wrist consistency loss $\mathcal L_{\mathrm{wrist}}$ aligns the wrist poses predicted by System~2 with those reconstructed from System~1 through forward kinematics in a common scene frame. $\lambda_r$ and $\lambda_w$ balance the two consistency losses.

\paragraph{Fine-tuning.}
Starting from the mid-training checkpoint, we fine-tune \ours{} on task-specific demonstrations $\mathcal D_R$ using the joint objective in Eq.~\eqref{eq:whole_body_objective}. System~2 adapts its interaction predictions to the robot's egocentric viewpoint and hand controls, while System~1 refines whole-body coordination to meet the specific demands of each task.

\subsection{Dataset Composition and Processing}
\label{sec:data_processing}

As shown in Fig.~\ref{fig:dataset}, our pretraining and mid-training datasets comprise 11{,}030 hours of egocentric manipulation demonstrations.

\paragraph{Egocentric human data $\mathcal D_E$.}
Our manipulation collection combines 8{,}210 hours of in-house recordings with 1{,}150 hours from EgoVerse~\citep{punamiya2026egoverse} and 640 hours from EgoDex~\citep{hoque2025egodex}. We align the coordinate axes across sources. Where the root is untracked, we use its estimated pose from preprocessing. We then express each wrist relative to the root at the same instant and select the six active coordinates of each retargeted hand by joint name. These 10{,}000 hours supply targets for $V_f$ and the full interaction $A$, including root motion, without requiring whole-body joint angles.

\paragraph{Paired whole-body motion $\mathcal D_W$.}
We pair 1{,}030 hours of egocentric video from Lightwheel (899 hours, \citealp{lightwheel2026egosuite}) and UnifoLM (131 hours, \citealp{unitree2026unifolmwbt}) with synchronized whole-body motion. We retarget the human motion to the Unitree G1 and apply robot arm textures to the demonstrator's arms in the corresponding video frames to reduce the visual gap between human and robot observations. Both $A$ and $M$ are derived from the same robot motion, ensuring a shared root trajectory and temporal alignment between wrist poses and body joint angles.

\paragraph{Task demonstrations $\mathcal D_R$.}
We use KODA~\citep{zhou2026koda} to convert human recordings into task-specific robot demonstrations. We further supplement these data with demonstrations collected through teleoperation on the physical Unitree G1.

\subsection{Closed-Loop Execution}
\label{sec:inference_execution}

During deployment, \ours{} updates its interaction and whole-body motion predictions asynchronously using the latest egocentric observations and proprioceptive states.

\paragraph{Accelerated inference.}
Systems~2 and~1 jointly generate future video and action trajectories over ten denoising steps. We accelerate this process through model compilation, mixed-precision inference, and DiT velocity caching. Specifically, we compile the transformer blocks of all three experts using \texttt{torch.compile} and perform inference in BF16. Future video predictions remain in latent space throughout execution, eliminating the need for RGB decoding. Following DreamZero~\citep{ye2026world} and OpenWAM~\citep{wang2026openwam}, we extend DiT velocity caching to all three prediction streams. If the cosine similarity between the velocity predictions from the two most recent full model evaluations is at least $0.99$ in every stream, we reuse the latest velocities for a single denoising step. Each reuse saves one joint forward pass while preserving the~original~denoising~schedule.

\paragraph{Toward continuous policy improvement.}
During real-world execution, we record time-aligned egocentric observations, proprioceptive states, and motion commands. Each successful rollout captures both the interaction with the environment and the coordinated whole-body motion that realizes it. As these trajectories accumulate, they can be incorporated into subsequent rounds of joint training for Systems~2 and~1, establishing a feedback loop between real-world deployment and policy improvement.

\section{Experiments}
\label{sec:experiments}
We evaluate \ours{} across a diverse range of humanoid whole-body loco-manipulation tasks in simulation and on a physical robot. Our experiments are designed to address four key questions.

\begin{itemize}
    \raggedright
    \item[Q1.] How does \ours{} compare with existing policies across diverse tasks and generalization settings on \mbox{LocoManiLab}~\citep{wang2026locomanilab} and HumanoidArena~\citep{wang2026humanoidarena}?
    \item[Q2.] How effectively does \ours{} coordinate locomotion and manipulation to accomplish real-world tasks compared with existing humanoid policies?
    \item[Q3.] What roles do large-scale egocentric pretraining, whole-body mid-training, and interaction-mediated asymmetric attention play in humanoid loco-manipulation?
    \item[Q4.] Can \ours{} adapt its whole-body behavior to unexpected disturbances and still complete the intended task?
\end{itemize}

\subsection{Training Details}
\label{sec:training_details}
\label{sec:experimental_setup}

\ours{} contains approximately 6.5B parameters across Systems~2 and~1. We initialize the 5B Video Expert from Wan2.2-TI2V-5B~\citep{wan2025wan22}, while the 1B Interaction Expert and the 0.5B Whole-Body Motion Expert are randomly initialized. Pretraining System~2 takes 168~hours on 64 NVIDIA H100 GPUs with a global batch size of 1{,}536 clips. During mid-training, we jointly train Systems~2 and~1 for 72~hours on 16 H100 GPUs with a global batch size of 384 clips. Both stages use AdamW with BF16 mixed precision and a 500-step linear warm-up followed by cosine decay. The peak learning rates are $10^{-5}$ for the Video Expert and $10^{-4}$ for the action experts. Finally, we fine-tune Systems~2 and~1 for each target task or benchmark. To ensure a fair comparison with the baselines, we conduct all benchmark and real-world evaluations without the continuous policy improvement strategy outlined in Section~\ref{sec:inference_execution}.

\subsection{Humanoid Loco-Manipulation in Simulation}
\label{sec:simulation}

\subsubsection{LocoManiLab}
\label{sec:locomanilab}

\paragraph{Experimental setup.}
LocoManiLab~\citep{wang2026locomanilab} comprises 102 atomic and 132 compositional tasks across 13 household scenes. We fine-tune separate policies for the two task groups using the benchmark demonstrations and evaluate both with the SONIC tracker~\citep{luo2025sonic}. Following the benchmark protocol, we evaluate the 100 seen tasks over 20 trials each. The 123 unseen tasks and the 11 tasks in unseen scenes are evaluated over 10 trials each.

For a given task, the success rate is the fraction of closed-loop trials that meet the benchmark's task-specific criteria. The overall score is the unweighted mean of these success rates across all 234 tasks. We compare \ours{} with published baselines evaluated under the same protocol, including \mbox{Diffusion Policy~\citep{chi2023diffusion}}, pretrained VLAs such as $\lambda_0$~\citep{lambda2026}, and the world-action model \mbox{Fast-WAM~\citep{yuan2026fast}}.

\begin{table*}[htbp]
\centering
\caption{\textbf{LocoManiLab success rates (\%).}
Overall gives equal weight to all 234 tasks. Bold and underline indicate
the highest and second-highest reported scores in each column, respectively.
Baselines are from the
\href{https://locomanilab.github.io/leaderboard.html}{official leaderboard}.}
\label{tab:locomanilab}
\smallskip
\small
\setlength{\tabcolsep}{3pt}
\renewcommand{\arraystretch}{1.20}
\begin{adjustbox}{max width=\linewidth}
\begin{tabular}{@{}l*{10}{c}@{}}
\toprule
& \multicolumn{3}{c}{Seen tasks} & \multicolumn{3}{c}{Unseen tasks}
& \multicolumn{3}{c}{Unseen scenes} & \\
\cmidrule(lr){2-4}\cmidrule(lr){5-7}\cmidrule(lr){8-10}
Method & Atomic & Compositional & Avg. & Atomic & Compositional & Avg. & Atomic & Compositional & Avg. & Overall $\uparrow$ \\
\midrule
Diffusion Policy~\citep{chi2023diffusion}     & 27.6 & 1.8 & 14.7 & 4.1 & 0.0 & 1.5 & 0.0 & 0.0 & 0.0 & 7.1 \\
StarVLA-$\alpha$~\citep{ye2026starvla}        & 47.6 & 13.5 & 30.6 & 6.7 & 1.2 & 3.3 & \locoBest{5.0} & 0.0 & 2.7 & 14.9 \\
X-VLA~\citep{zheng2025xvla}                   & 54.5 & 6.0 & 30.3 & 5.2 & 2.9 & 3.7 & \underline{1.7} & 4.0 & 2.7 & 15.0 \\
$\Psi_0$~\citep{wei2026psi0}                  & 55.1 & 9.0 & 32.1 & 8.0 & 1.7 & 4.1 & 0.0 & 0.0 & 0.0 & 15.8 \\
PRTS~\citep{zhang2026prts}                    & 37.0 & 34.3 & 35.7 & 3.5 & 7.0 & 5.7 & \underline{1.7} & 4.0 & 2.7 & 18.4 \\
Fast-WAM~\citep{yuan2026fast}                 & 52.8 & 28.6 & 40.7 & 7.8 & 4.2 & 5.5 & \underline{1.7} & 4.0 & 2.7 & 20.4 \\
SmolVLA~\citep{shukor2025smolvla}             & 73.9 & 17.4 & 45.7 & 6.7 & 2.5 & 4.1 & \underline{1.7} & 6.0 & 3.6 & 21.8 \\
InternVLA-A1.5~\citep{ma2026internvla}        & 70.7 & 36.7 & 53.7 & 11.5 & 9.9 & 10.5 & 0.0 & 18.0 & 8.2 & 28.8 \\
GR00T N1.7~\citep{nvidia2026grootn17}         & 82.3 & 54.1 & 68.2 & 11.3 & 11.7 & 11.5 & \underline{1.7} & 12.0 & 6.4 & 35.5 \\
$\pi_{0.5}$~\citep{intelligence2025pi05}      & 84.4 & 51.0 & 67.7 & 12.6 & 13.6 & 13.3 & \underline{1.7} & 24.0 & 11.8 & 36.5 \\
$\lambda_0$~\citep{lambda2026}                & 88.3 & 63.2 & 75.8 & 12.0 & 10.6 & 11.1 & \underline{1.7} & 18.0 & 9.1 & 38.7 \\
DM0.5~\citep{dexmal2026dm05}                  & \underline{90.1} & 65.7 & 77.9 & 16.3 & 16.8 & 16.6 & 0.0 & \locoBest{34.0} & \locoBest{15.5} & 42.7 \\
Xiaomi-Robotics-1~\citep{team2026xiaomi}      & 85.2 & \underline{75.1} & \underline{80.2} & \locoBest{23.7} & \locoBest{26.1} & \locoBest{25.2} & 0.0 & 18.0 & 8.2 & \underline{47.9} \\
\midrule
\rowcolor{GammaPurple!7}
\ours{} \textbf{(Ours)} & \locoBest{90.7} & \locoBest{79.5} & \locoBest{85.1} & \underline{20.9} & \underline{25.1} & \underline{23.5} & 0.0 & \underline{28.0} & \underline{12.7} & \locoBest{49.3} \\
\bottomrule
\end{tabular}
\end{adjustbox}
\end{table*}

\paragraph{Results.}
As shown in Table~\ref{tab:locomanilab}, \ours{} achieves the highest overall success rate of 49.3\% across 234 tasks, surpassing Xiaomi-Robotics-1 by 1.4 percentage points. On the 100 seen tasks, \ours{} ranks first in both categories, achieving 90.7\% success on atomic tasks and 79.5\% on compositional tasks. Its advantage over the strongest baseline in each category is more pronounced on compositional tasks, reaching 4.4 percentage points compared with 0.6 points on atomic tasks. Compositional tasks require sustained coordination across successive interactions, as the robot's position and posture at the end of one interaction constrain how it can initiate the next. This requirement aligns with the coarse-to-fine design of \ours{}, where jointly predicted root and wrist trajectories guide whole-body motion generation across successive interactions. Beyond the training distribution, \ours{} ranks second on both unseen tasks and unseen scenes, achieving success rates of 23.5\% and 12.7\%, respectively.


\subsubsection{HumanoidArena}
\label{sec:humanoidarena}

\paragraph{Experimental setup.}
HumanoidArena Base~\citep{wang2026humanoidarena} comprises three human--object interaction (HOI) tasks and four human--scene interaction (HSI) tasks. We fine-tune \ours{} on the benchmark demonstrations and follow the official evaluation protocol. Each task is evaluated over 60 trials across three public seeds, yielding 420 trials in total. The overall score is the unweighted mean of the seven task success rates.

Table~\ref{tab:humanoidarena} presents the results under two training strategies. In the \emph{single-task} setting, methods such as WB-WAM~\citep{qin2026wbwam} train a separate policy for each task. In the \emph{multi-task} setting, methods such as Kimodo-Policy~\citep{wang2026kimodopolicy} train a single policy jointly on all seven tasks.

\begin{table*}[!htbp]
    \centering
    \caption{\textbf{HumanoidArena Base success rates (\%).} We compare \ours{} with baselines from the \href{https://humanoidarena.github.io/\#leaderboard}{official leaderboard}, excluding agent-based methods. We report means $\pm$ standard deviations across seeds where available. All seven tasks carry equal weight. Bold and underline mark the best and second-best scores in each column, respectively.}
    \label{tab:humanoidarena}
    \small
    \newcommand{\arenaSD}[1]{\mbox{\scriptsize\textcolor{black!72}{$\pm$#1}}}
    \setlength{\tabcolsep}{2.2pt}
    \renewcommand{\arraystretch}{1.20}
    \begin{adjustbox}{max width=\linewidth}
    \begin{tabular}{@{}l*{11}{c}@{}}
    \toprule
    & & \multicolumn{4}{c}{Human--object interaction (HOI)} & \multicolumn{5}{c}{Human--scene interaction (HSI)} & \\
    \cmidrule(lr){3-6}\cmidrule(lr){7-11}
    Method & Training & Football & DoubleDesk & P\&PBox & Avg. & OpenDoor & SitSofa & Boxing & VisNavi & Avg. & Overall $\uparrow$ \\
    \midrule
    ACT~\citep{zhao2023act}                    & Single-task & 16.7\arenaSD{6.2} & 18.3\arenaSD{4.7} & 56.7\arenaSD{6.2} & 30.56 & 78.3\arenaSD{9.4} & 73.3\arenaSD{8.5} & 56.7\arenaSD{6.2} & 33.3\arenaSD{2.4} & 60.42 & 47.62 \\
    FM~\citep{lipman2023flow}                  & Single-task & 13.3\arenaSD{2.4} & 38.3\arenaSD{4.7} & 73.3\arenaSD{6.2} & 41.67 & 70.0\arenaSD{4.1} & 15.0\arenaSD{7.1} & 70.0\arenaSD{8.2} & 38.3\arenaSD{14.3} & 48.33 & 45.48 \\
    DP~\citep{chi2023diffusion}                & Single-task & 45.0\arenaSD{10.8} & 36.7\arenaSD{4.7} & 75.0\arenaSD{4.1} & 52.22 & 85.0\arenaSD{10.8} & 78.3\arenaSD{14.3} & 76.7\arenaSD{2.4} & 23.3\arenaSD{6.2} & 65.83 & 60.00 \\
    $\pi_{0.5}$~\citep{intelligence2025pi05}   & Single-task & 10.0\arenaSD{4.1} & 43.3\arenaSD{6.2} & 71.7\arenaSD{11.8} & 41.67 & 66.7\arenaSD{6.2} & 73.3\arenaSD{2.4} & 70.0\arenaSD{0.0} & 23.3\arenaSD{6.2} & 58.33 & 51.19 \\
    HuGe-OFT~\citep{liu2026huge}               & Multi-task  & 48.3 & 0.0 & 53.3 & 33.89 & 75.0 & 55.0 & 73.3 & 73.3 & 69.17 & 54.05 \\
    HuGe-Pi~\citep{liu2026huge}                & Multi-task  & 63.3 & 11.7 & 76.7 & 50.56 & 88.3 & 83.3 & 68.3 & 63.3 & 75.83 & 65.00 \\
    HuGe-GR00T~\citep{liu2026huge}             & Multi-task  & \underline{71.7} & 15.0 & 81.7 & 56.11 & 95.0 & 78.3 & 68.3 & 56.7 & 74.58 & 66.67 \\
    Kimodo-Policy~\citep{wang2026kimodopolicy} & Multi-task  & 40.0\arenaSD{4.1} & 38.3\arenaSD{2.4} & \underline{90.0}\arenaSD{4.1} & 56.10 & 95.0\arenaSD{4.1} & \locoBest{96.7}\arenaSD{4.7} & 68.3\arenaSD{10.3} & \underline{76.7}\arenaSD{8.5} & 84.17 & 72.14 \\
    WB-WAM~\citep{qin2026wbwam}                & Single-task & 70.0\arenaSD{8.2} & \underline{65.0}\arenaSD{4.1} & 86.7\arenaSD{2.4} & \underline{73.90} & \locoBest{98.3}\arenaSD{2.4} & \underline{95.0}\arenaSD{4.1} & \underline{81.7}\arenaSD{2.4} & \underline{76.7}\arenaSD{4.7} & \locoBest{87.92} & \underline{81.91} \\
    \midrule
    \rowcolor{GammaPurple!7}
    \ours{}                                    & Single-task & \locoBest{81.7}\arenaSD{8.5} & \locoBest{68.3}\arenaSD{6.2} & \locoBest{95.0}\arenaSD{0.0} & \locoBest{81.67} & \underline{96.7}\arenaSD{2.4} & 88.3\arenaSD{6.2} & \locoBest{83.3}\arenaSD{2.4} & \locoBest{81.7}\arenaSD{8.5} & \underline{87.50} & \locoBest{85.00} \\
    \rowcolor{teal!7}
    \ours{}                                    & Multi-task  & 63.3\arenaSD{6.2} & 53.3\arenaSD{4.7} & 83.3\arenaSD{2.4} & 66.67 & \underline{96.7}\arenaSD{2.4} & 80.0\arenaSD{7.1} & 70.0\arenaSD{10.8} & \underline{76.7}\arenaSD{6.2} & 80.83 & 74.76 \\
    \bottomrule
    \end{tabular}
    \end{adjustbox}
    \par\smallskip
\end{table*}

\noindent
\begin{minipage}[t]{0.47\linewidth}
    \vspace{0pt}
    \setlength{\parskip}{5pt}
    \hyphenpenalty=1800
\paragraph{Results.}
As shown in Table~\ref{tab:humanoidarena}, \ours{} achieves the highest overall success rate under both training strategies, reaching 85.00\% in the \emph{single-task} setting and 74.76\% in the \emph{multi-task} setting. The advantage of \ours{} is particularly pronounced on HOI tasks, as illustrated in Fig.~\ref{fig:arena_compare}. In the single-task setting, \ours{} outperforms WB-WAM by 7.77 percentage points. This advantage extends to the multi-task setting, where \ours{} surpasses Kimodo-Policy by 10.57 percentage points. On HSI tasks, WB-WAM and Kimodo-Policy lead their respective groups.

DoubleDesk illustrates the importance of coordinating locomotion and object manipulation. In this task, the robot must carry a hammer between desks and position it over a basket before release. Successful placement requires the robot to coordinate its final approach with the reach of its arm. By jointly anticipating root and wrist trajectories, System~2 guides System~1 in coordinating these movements, consistent with the leading performance of \ours{} on DoubleDesk under both training strategies.
\end{minipage}\hfill
\begin{minipage}[t]{0.5\linewidth}
    \vspace{0pt}
    \centering
    \captionsetup{type=figure,skip=4pt} 
    \includegraphics[width=\linewidth]{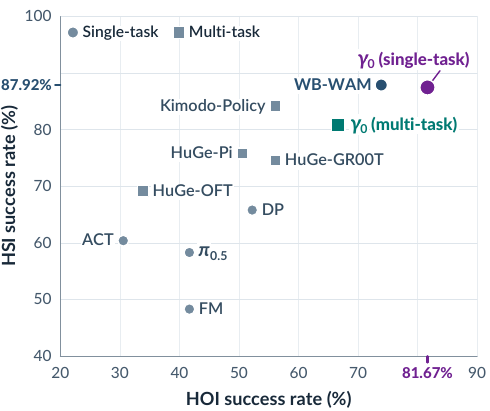}
    \caption{\textbf{HumanoidArena Base.} Each point corresponds to a row in Table~\ref{tab:humanoidarena}. The highlighted axis labels mark the highest mean success rate for each task group.}
    \label{fig:arena_compare}
\end{minipage}

\FloatBarrier

\subsection{Real-World Humanoid Loco-Manipulation}
\label{sec:real_world}

\begin{table}[!b]
    \centering
    \captionsetup{skip=6pt}
    \caption{\textbf{Real deployment results.} Progress (Prog.) is averaged over 10 trials per task and 40 trials overall. SR denotes success rate. Bold and underline mark the best and second-best scores, respectively.}
    \label{tab:real_world}
    \small
    \setlength{\tabcolsep}{3pt}
    \renewcommand{\arraystretch}{1.32}
    \begin{adjustbox}{width=\linewidth}
    \begin{tabular}{l*{11}{c}}
    \toprule
    \multirow{2}{*}{\textbf{Policy}} & \multicolumn{2}{c}{\textbf{(a) Put away the cup}} & \multicolumn{2}{c}{\textbf{(b) Fetch a drink}} & \multicolumn{2}{c}{\textbf{(c) Move the pillow}} & \multicolumn{2}{c}{\textbf{(d) Make the bed}} & \multicolumn{3}{c}{\textbf{Overall}} \\
    \cmidrule(lr){2-3}\cmidrule(lr){4-5}\cmidrule(lr){6-7}\cmidrule(lr){8-9}\cmidrule(lr){10-12}
    & Success & Prog. (\%) & Success & Prog. (\%) & Success & Prog. (\%) & Success & Prog. (\%) & Success & SR (\%) & Prog. (\%) \\
    \midrule
    Fast-WAM & 3/10 & 61.7 & 1/10 & 44.9 & 1/10 & 41.7 & 0/10 & 21.8 & 5/40 & 12.5 & 42.5 \\
    GR00T N1.7 & 5/10 & 72.2 & 2/10 & 42.5 & 1/10 & 47.7 & 0/10 & 29.0 & 8/40 & 20.0 & 47.9 \\
    WB-WAM & \underline{8/10} & \underline{87.2} & 3/10 & 56.0 & \underline{5/10} & \underline{77.2} & \underline{3/10} & \underline{54.1} & 19/40 & 47.5 & 68.6 \\
    Xiaomi-Robotics-1 & \locoBest{10/10} & \locoBest{100.0} & \underline{5/10} & \underline{69.8} & 4/10 & 74.9 & 2/10 & 47.1 & \underline{21/40} & \underline{52.5} & \underline{73.0} \\
    \midrule
    \rowcolor{GammaPurple!7}
    \ours{} & \locoBest{10/10} & \locoBest{100.0} & \locoBest{7/10} & \locoBest{85.6} & \locoBest{7/10} & \locoBest{91.6} & \locoBest{6/10} & \locoBest{81.4} & \locoBest{30/40} & \locoBest{75.0} & \locoBest{89.6} \\
    \bottomrule
    \end{tabular}
    \end{adjustbox}
\end{table}

\begin{figure}[!t]
    \centering
    \captionsetup{skip=8pt}
    \includegraphics[trim=7.44bp 11.76bp 11.04bp 6.96bp,width=\linewidth]{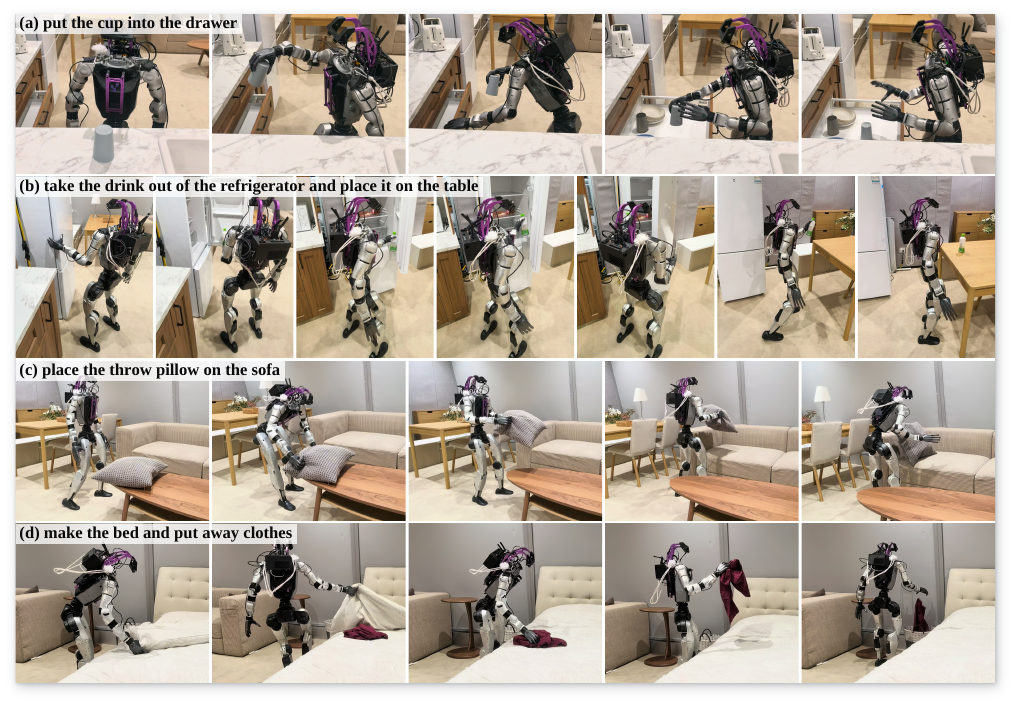}
    \caption{\textbf{Household tasks on the real robot.} Each row shows one rollout of \ours{} from left to right.}
    \label{fig:gamma0_real_tasks}
\end{figure}

\begingroup
\titlespacing*{\paragraph}{0pt}{8pt}{1em}
\paragraph{Experimental setup.}
We conduct real-world experiments on a Unitree G1 with a modified head that houses a ZED Mini camera for egocentric RGB observations. The robot is equipped with a pair of BrainCo Revo~2 dexterous hands for object manipulation. Policy inference runs on a single NVIDIA RTX~4090 GPU. For a fair comparison, \ours{} and all baselines use the same ECHO controller~\citep{wang2026echo} for whole-body motion tracking at 50\,Hz. As described in Section~\ref{sec:inference_execution}, \ours{} updates its motion references \mbox{asynchronously during execution}.

\paragraph{Evaluation protocol.}
The four household tasks in Fig.~\ref{fig:gamma0_real_tasks} require the robot to coordinate locomotion with object manipulation. We evaluate each of the five policies in ten trials per task, yielding 200 trials in total. A trial is successful if the robot completes the entire task without external assistance. To capture partial completion, we measure progress as the percentage of reference execution steps completed in each trial, including failures.

\paragraph{Results.}
As shown in Table~\ref{tab:real_world}, \ours{} achieves the highest overall success rate of 75.0\% and mean progress of 89.6\%, outperforming the strongest baseline by 22.5 and 16.6 percentage points, respectively. It leads on both metrics in three of the four tasks and matches Xiaomi-Robotics-1 on the remaining task.\par
\endgroup

The largest performance gain occurs in the bed-making task, where \ours{} achieves a success rate of 60.0\% and mean progress of 81.4\%, compared with 30.0\% and 54.1\% for WB-WAM, the strongest baseline on this task. This task is particularly sensitive to hand placement. Because the blanket is thin, even a small positioning error can cause the robot to lift the entire blanket when attempting to straighten a specific section. A precise grasp requires the robot to coordinate its posture and hand movements as it leans over the bed.

As illustrated in Fig.~\ref{fig:gamma0_real_tasks}(d), the robot must further adjust its stance while pulling the blanket, then reposition itself to pick up the clothes and place them in the basket. These successive interactions place different demands on whole-body coordination. By jointly anticipating root and wrist trajectories, System~2 provides System~1 with explicit interaction guidance as the robot adjusts its posture and transitions between manipulation goals.

\subsection{Ablation Studies}
\label{sec:ablations}

\subsubsection{Egocentric Pretraining and Whole-Body Mid-Training}
\label{sec:stage_ablations}

\paragraph{Experimental setup.}
We examine the contributions of egocentric pretraining and whole-body mid-training by removing each stage individually. Without pretraining, we initialize the Video Expert from Wan2.2 and the Interaction Expert from scratch before mid-training. Without mid-training, we directly fine-tune the pretrained System~2 together with a randomly initialized System~1 on downstream demonstrations.

\paragraph{Results.}
As shown in Table~\ref{tab:stage_ablation}, \ours{} achieves an overall success rate of 49.3\%, compared with 36.0\% without egocentric pretraining and 32.8\% without whole-body mid-training. The benefits of both stages are particularly pronounced on compositional tasks. On seen compositions, \ours{} outperforms the variants without pretraining and without mid-training by 30.3 and 40.0 percentage points, respectively, compared with corresponding margins of 14.0 and 10.2 points on seen atomic tasks.

The variant without mid-training retains the interaction priors acquired by System~2 during pretraining, yet System~1 must learn to translate these priors into coordinated whole-body motion solely from task-specific demonstrations. Its substantial performance gap on compositional tasks suggests that learning this correspondence across diverse interactions before fine-tuning is particularly valuable for coordinating transitions between successive skills. This advantage extends to unseen compositional tasks, where \ours{} achieves 25.1\% success, more than twice the 10.9\% achieved without mid-training.

\begin{table}[!t]
    \centering
    \captionsetup{skip=3pt}
    \caption{\textbf{Ablation studies on LocoManiLab (\%).}}
    \label{tab:stage_ablation}
    \small
    \setlength{\tabcolsep}{3pt}
    \renewcommand{\arraystretch}{1.04}
    \begin{adjustbox}{max width=\linewidth}
    \begin{tabular}{l*{10}{c}}
    \toprule
    & \multicolumn{3}{c}{Seen tasks (100)} & \multicolumn{3}{c}{Unseen tasks (123)} & \multicolumn{3}{c}{Unseen scenes (11)} & Overall \\
    \cmidrule(lr){2-4}\cmidrule(lr){5-7}\cmidrule(lr){8-10}
    Variant & Atomic & Compositional & Avg. & Atomic & Compositional & Avg. & Atomic & Compositional & Avg. & (234) \\
    \midrule
    w/o pretraining  & 76.7 & 49.2 & 63.0 & 18.5 & 15.7 & 16.7 & 0.0 & 14.0 & 6.4 & 36.0 \\
    w/o mid-training & 80.5 & 39.5 & 60.0 & 16.7 & 10.9 & 13.1 & 0.0 & 14.0 & 6.4 & 32.8 \\
    w/ $V_0 \rightarrow M$ & 80.2 & 55.3 & 67.8 & 18.7 & 14.3 & 15.9 & 1.7 & 14.0 & 7.3 & 37.7 \\
    \midrule
    \rowcolor{GammaPurple!7}
    \ours{} (full)   & 90.7 & 79.5 & 85.1 & 20.9 & 25.1 & 23.5 & 0.0 & 28.0 & 12.7 & 49.3 \\
    \bottomrule
    \end{tabular}
    \end{adjustbox}
\end{table}

\subsubsection{Visual Information Flow}
\label{sec:mask_ablation}

\paragraph{Experimental setup.}
In \ours{}, System~1 receives visual context only through the interaction states of System~2. The $V_0 \rightarrow M$ variant additionally allows motion tokens to attend directly to current image tokens. Both policies retain mutual attention between future video and interaction tokens.

To complement the quantitative evaluation in Table~\ref{tab:stage_ablation}, we examine which visual cues guide whole-body motion generation under different attention masks. For each policy, the 48-step whole-body motion predicted from the original observation serves as a reference. We then apply Gaussian blur to one $32\times32$ patch at a time, moving the window across the image with a stride of 16 pixels. For each perturbed image, the policy repeats inference with the instruction, proprioceptive state, and initial noise held fixed. We quantify the influence of each patch by the root-mean-square (RMS) difference between the original and perturbed motion predictions across all time steps and motion dimensions. Averaging the scores of overlapping patches at each pixel yields the heatmaps in Fig.~\ref{fig:gamma0_lml_evidence}, where brighter regions indicate a greater influence on whole-body motion generation.

\noindent\begin{minipage}{\linewidth}
    \centering
    \captionsetup{type=figure,skip=5pt}
    \includegraphics[width=\linewidth]{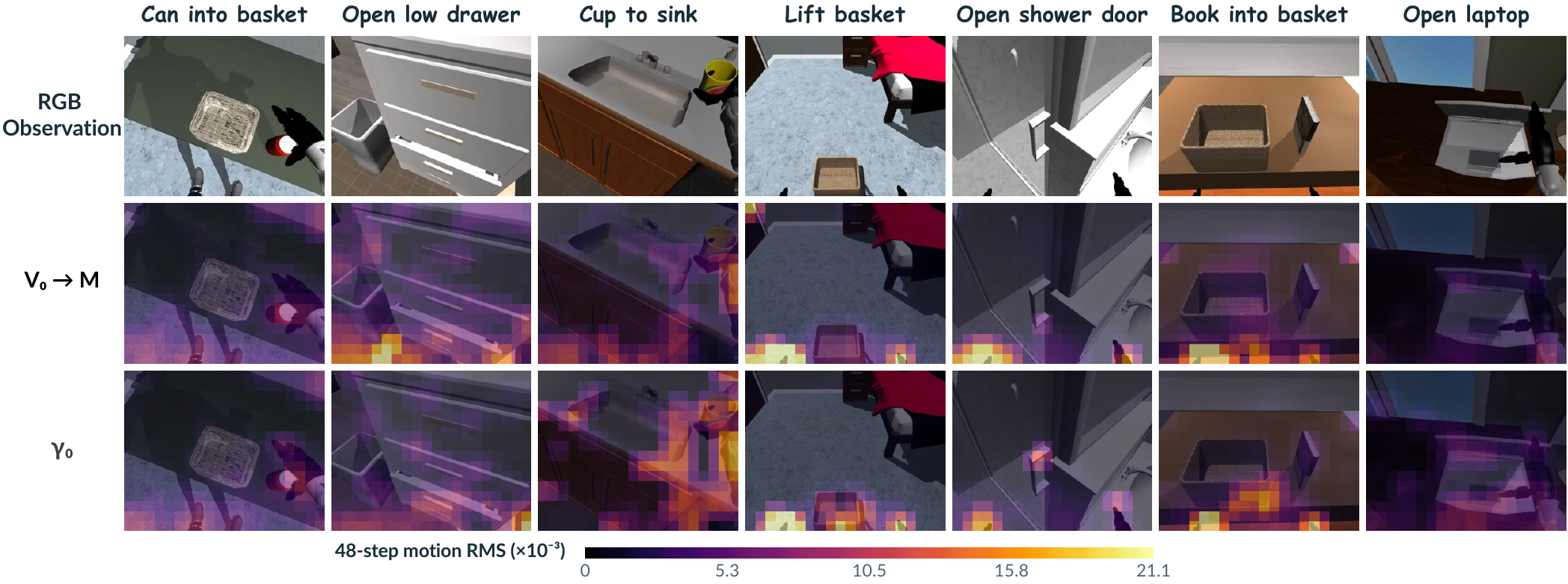}
    \caption{\textbf{Visual Cues for Whole-Body Motion Generation on LocoManiLab.} The middle and bottom rows show the visual influence maps of the $V_0 \rightarrow M$ variant and \ours{}, respectively. Brighter regions indicate greater changes in predicted whole-body motion under local image perturbations. All heatmaps share the same color scale.}
    \label{fig:gamma0_lml_evidence}
\end{minipage}

\paragraph{Results.}
As shown in Table~\ref{tab:stage_ablation}, \ours{} achieves an overall success rate of 49.3\%, compared with 37.7\% for the $V_0 \rightarrow M$ variant. The performance gap is particularly pronounced on compositional tasks, where \ours{} leads by 24.2 percentage points on seen tasks and 10.8 points on unseen tasks. The visual influence maps in Fig.~\ref{fig:gamma0_lml_evidence} further show how the two policies use visual cues to guide whole-body motion. In \emph{Lift basket}, blurring the door in the upper-left corner of the image changes the motion predicted by the $V_0 \rightarrow M$ variant more than blurring the basket itself. In \emph{Open low drawer}, blurring the target handle affects both policies, but blurring the adjacent floor has less effect on \ours{}. In \emph{Open shower door}, the maps suggest that \ours{} relies more on visual cues around the door handle.

These observations suggest that routing visual information through the interaction states of System~2 encourages System~1 to prioritize visual cues relevant to the intended manipulation while reducing its reliance on task-irrelevant visual cues.

\FloatBarrier

\subsection{Robustness to External Disturbances}
\label{sec:robustness}

\begin{figure}[!htbp]
    \centering
    \includegraphics[width=\linewidth]{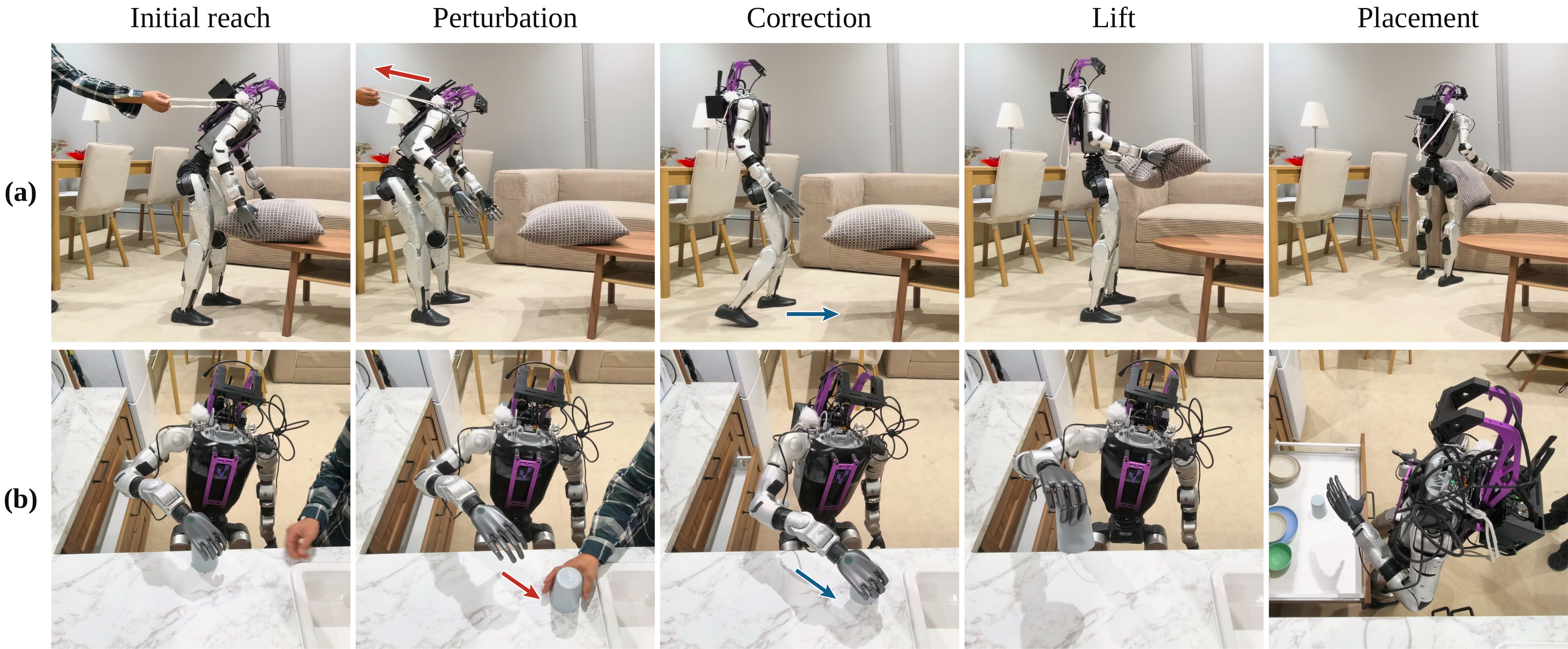}
    \caption{\textbf{Recovery from external disturbances.} Red arrows mark the disturbances and blue arrows show the robot's response. (a) The robot steps forward to reach the pillow, then lifts it with both hands and places it on the sofa. (b) The robot redirects its hand toward the displaced cup, grasps it, and places it in the drawer.}
    \label{fig:gamma0_recovery}
\end{figure}

We further investigate the robustness of \ours{} to external disturbances during real-world task execution. As illustrated in Fig.~\ref{fig:gamma0_recovery}, we introduce two types of disturbances during task execution. In the first trial, an experimenter pulls the robot backward as it reaches for the pillow. In the second, just as the robot closes its fingers around the cup, the experimenter interrupts the grasp by moving the cup to a new position on the counter. Throughout both trials, the task instruction remains unchanged, and \ours{} continuously replans based on the latest egocentric observations and proprioceptive state.

In response to the backward pull, the robot takes a corrective step forward to bring the pillow within reach of both hands. When the cup is displaced, the robot adjusts its reaching trajectory toward the new grasp location. Both tasks are successfully completed without further human intervention. These results illustrate how closed-loop replanning enables \ours{} to adapt both whole-body motion and hand trajectories to unexpected disturbances during manipulation.

\FloatBarrier

\section{Conclusion}

In this report, we presented \ours{}, a coarse-to-fine world-action model for humanoid whole-body loco-manipulation. Our approach builds on the observation that the same hand--object interaction can be realized through different whole-body motions. Guided by this observation, \ours{} organizes humanoid loco-manipulation into three levels of abstraction. System~2 anticipates physical interactions and their visual consequences, System~1 generates coordinated whole-body motion to realize the anticipated interactions, and System~0 executes the resulting motion through high-frequency feedback control. Interaction-mediated asymmetric attention couples Systems~2 and~1 during joint denoising. Our analysis suggests that this design helps System~1 prioritize task-relevant visual cues. This hierarchical design further enables us to leverage human demonstrations with different levels of motion annotation. Through a progressive training recipe, \ours{} acquires interaction priors from large-scale egocentric human manipulation data, learns to realize these interactions through whole-body mid-training, and adapts to specific tasks through fine-tuning.

Our experiments highlight the close relationship between mobility and dexterity in humanoid loco-manipulation. How a humanoid completes one interaction shapes its ability to perform the next. This relationship becomes particularly evident in compositional tasks, where the benefits of our coarse-to-fine approach are most pronounced. Even when the manipulation goal remains unchanged, variations in the relative position of the robot and the object may require substantially different whole-body movements. The recovery behaviors observed during real-world deployment illustrate this flexibility, as the robot adapts its stance and reaching trajectory to preserve the intended interaction under external disturbances. These findings suggest that anticipating how a humanoid interacts with its surroundings provides a natural basis for learning how its entire body should move.

\bibliographystyle{plainnat}
\bibliography{example}

\end{document}